\documentclass[10pt,twocolumn,letterpaper]{article}
\usepackage[OT1]{fontenc}

\usepackage[pagenumbers]{cvpr}      

\usepackage{amsmath,amssymb}
\usepackage{algorithm}
\usepackage{algpseudocode}
\usepackage{placeins} 

\usepackage{booktabs}
\usepackage{multirow}

\usepackage{tikz}
\usetikzlibrary{svg.path}

\definecolor{cvprblue}{rgb}{0.21,0.49,0.74}
\usepackage[pagebackref,breaklinks,colorlinks,allcolors=cvprblue]{hyperref}

\def\confName{CVPR}
\def\confYear{2027}

\title{PhaseTex: Phase-Guided Multi-View Texture Attacks on Vision-Language-Action Models}

\author{Haichao Wang \quad Xin Li \quad Li Zhou\\
Dongxi Li \quad Mingqiang Wei \quad Yanwen Guo}

\begin{document}
\maketitle
\begin{abstract}
Vision-language-action (VLA) models enable versatile robotic manipulation, yet their reliance on visual observations exposes them to adversarial perturbations on the objects they manipulate. Existing object-texture attacks optimize action or feature deviations to effectively disrupt source models, but their effectiveness drops substantially in cross-model tests. We introduce \textbf{PhaseTex}, a phase-guided object-texture attack optimized on a white-box surrogate for black-box transfer across VLA models, grounding texture optimization in the behaviors required for task completion. PhaseTex couples phase-stratified sampling with phase-conditioned objectives that disrupt approach, grasp, carry, and place. We complement these behavioral objectives with action--pixel deviation (APD), which jointly increases deviations in continuous actions and normalized input pixels from clean references. PhaseTex's multi-view extension, \textbf{MV-PhaseTex}, jointly optimizes a shared texture over paired external- and wrist-camera observations through a frozen surrogate, expanding the visual coverage of the attack objective. Experiments on LIBERO demonstrate strong source-model disruption and cross-model attack effectiveness. On LIBERO-Spatial, PhaseTex achieves a 95.4\% task failure rate on OpenVLA; MV-PhaseTex reaches 97.8\% after transfer to OpenVLA-OFT, compared with 70.6\% for Tex3D, while retaining strong attack effectiveness on the source model.
\end{abstract}
    
\begin{figure}[t]
    \centering
    \includegraphics[width=\linewidth]{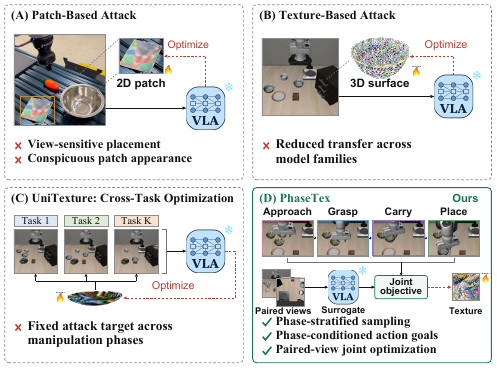}
    \caption{\textbf{Visual attack paradigms.} PhaseTex targets manipulation phases; MV-PhaseTex optimizes a shared object texture across camera views. Panels (A--C) are adapted from~\cite{wang2025vlaattack}, \cite{chen2026tex3d}, and~\cite{dai2026unitexture}, respectively.}
    \label{fig:teaser}
\end{figure}

\section{Introduction}
\label{sec:intro}

Vision-language-action (VLA) models connect visual perception and language understanding to robot control, enabling manipulation from natural-language instructions~\cite{kim2024openvla,kim2025oft,black2025pi0}. This connection exposes robot behavior to adversarial appearance changes that alter control commands and disrupt execution~\cite{wang2025vlaattack,chen2026tex3d}. Transferable attacks extend this threat to policies unavailable during optimization, motivating object textures that remain effective across changing manipulation states and observations.

Existing VLA attacks exploit instructions, image patches, and object surfaces~\cite{jones2025robotgcg,wang2025vlaattack,chen2026tex3d}. Transfer-oriented patch attacks combine feature, attention, and semantic objectives~\cite{lu2026uparfas}. For object surfaces, Tex3D provides differentiable rendering and emphasizes behaviorally critical trajectory frames~\cite{chen2026tex3d}. Building on this foundation, we investigate how phase-specific behavioral objectives and broader camera coverage can strengthen texture transfer while retaining source-model effectiveness.

Two challenges motivate this design. First, the effect of an action deviation depends on manipulation progress: opening the gripper interrupts grasping or carrying but is necessary for placement, while translation must shift from approaching the object to reaching a destination. Second, external and wrist cameras observe different projections of the same surface. Optimization through one external-camera stream leaves the wrist projection uncovered, complicating transfer to policies with native multi-camera inputs, such as OpenVLA-OFT~\cite{kim2025oft}. These challenges are coupled: a transferable texture must disrupt the behavior needed at the current stage while maintaining its effect across the camera projections used by another policy.

We introduce \textbf{PhaseTex} (Fig.~\ref{fig:teaser}), a phase-guided object-texture attack built on Tex3D's rendering pipeline. Clean rollouts supply approach, grasp, carry, and place observations, identified from simulator geometry and gripper commands. Phase-stratified sampling combines these stages with objectives that oppose their required translation or gripper behaviors. Action--pixel deviation (APD) complements this guidance by increasing deviations from clean actions and normalized input pixels under transformation augmentation. Optimization changes only the texture; the policy, geometry, and instruction remain fixed, and the learned texture stays fixed during evaluation.

Our multi-view extension, \textbf{MV-PhaseTex}, jointly optimizes this texture over paired external and wrist observations. Each view passes independently through the same frozen, single-image OpenVLA surrogate, and their losses contribute to one shared update. This preserves the surrogate architecture while covering both surface projections. Target policies retain their native observations and controllers, with neither target gradients nor target-side optimization required.

On LIBERO-Spatial~\cite{liu2023libero}, PhaseTex achieves 95.4\% task failure on OpenVLA (Table~\ref{tab:exp_source}) and 90.6\% after transfer to OpenVLA-OFT, compared with Tex3D's published 70.6\% transfer result~\cite{chen2026tex3d}. MV-PhaseTex further raises target failure to 97.8\% (Table~\ref{tab:exp_transfer}).

Our contributions are threefold:
\begin{itemize}
    \item Phase-conditioned behavioral objectives couple phase-stratified sampling with translation and gripper disruption across manipulation stages.
    \item Multi-view optimization extends phase guidance to one shared texture across external and wrist views through a frozen single-image surrogate.
    \item Experiments demonstrate strong source-model attacks and improved cross-model transfer, reaching 97.8\% target failure with MV-PhaseTex on LIBERO-Spatial.
\end{itemize}

\section{Related Work}
\label{sec:related_work}

\subsection{Vision-Language-Action Models}
Vision-language-action (VLA) models translate visual observations and language instructions into robot actions, extending vision-language representations to closed-loop control~\cite{zitkovich2023rt2,kim2024openvla}. Their action-generation mechanisms range from discrete-token prediction to continuous-action generation~\cite{brohan2023rt1,ghosh2024octo}, while hybrid architectures connect autoregressive reasoning with continuous control~\cite{wen2025diffusionvla}. OpenVLA illustrates the token-based route by predicting discretized actions autoregressively~\cite{kim2024openvla}, whereas $\pi_0$ uses flow matching to generate continuous action sequences conditioned on vision-language features~\cite{black2025pi0}. Subsequent work improves decoding efficiency and generalization through architectural refinements and broader training data~\cite{kim2025oft,black2025pi05}. Improved task performance, however, does not ensure robustness to adversarial inputs~\cite{wang2025vlaattack,chen2026tex3d}. By manipulating visual observations or language instructions, an adversary can influence action predictions and disrupt task execution~\cite{jones2025robotgcg,wang2025vlaattack}.

\subsection{Adversarial Attacks on VLA Models}
VLA attacks perturb language instructions~\cite{jones2025robotgcg}, visual observations~\cite{wang2025vlaattack,zhang2025advla}, or language--vision alignment~\cite{yan2025vlafool}. Transferable patches extend attacks across policies~\cite{lu2026uparfas}. Surface-based attacks bind perturbations to object geometry through differentiable rendering~\cite{xiao2019meshadv}, with transformation-aware optimization improving robustness across viewpoints~\cite{athalye2018eot,liang2025grac}.

Tex3D uses latent dynamics to weight frames and optimizes action deviation or a prescribed erroneous trajectory~\cite{chen2026tex3d}. Its weighting allocates optimization effort over time, but its objectives do not explicitly derive translation and gripper disruption from manipulation-phase requirements. UniTexture optimizes a texture shared across tasks toward a fixed attacker-specified target in selected action dimensions~\cite{dai2026unitexture}. This target does not change with phase, although the same action direction can oppose one stage and support another.

Building on Tex3D's rendering pipeline, PhaseTex couples phase-stratified sampling with translation and gripper objectives that oppose each stage's required behavior. For example, it promotes gripper opening during grasping and carrying but suppresses intended release during placement. MV-PhaseTex jointly optimizes these objectives over paired external and wrist views, extending phase-guided behavioral disruption across camera inputs for cross-model transfer.

\section{Methodology}
\label{sec:method}

\begin{figure*}[!t]
  \centering
  \includegraphics[width=\textwidth]{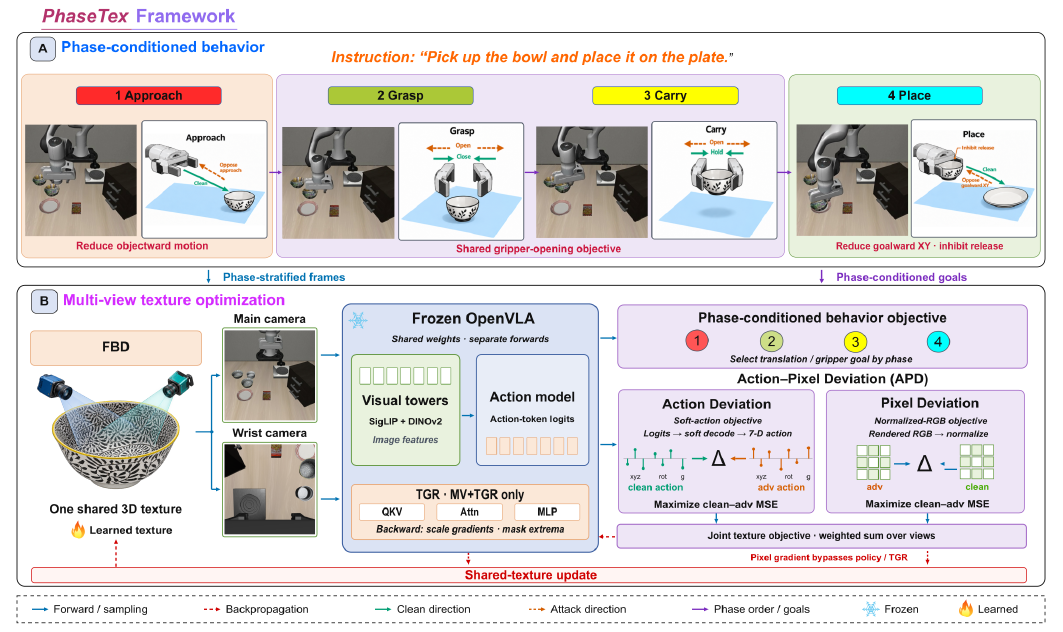}
  \caption{\textbf{PhaseTex framework.} Phase-stratified observations and behavioral objectives guide a shared object texture, augmented by action--pixel deviation (APD). MV-PhaseTex aggregates external and wrist-view gradients through the same frozen surrogate. TGR~\cite{zhang2023tgr} is used only in the MV+TGR comparison.}
  \label{fig:phasetex_framework}
\end{figure*}

\subsection{Problem Formulation}
\label{sec:method_setup}

We optimize one object texture per task using a frozen OpenVLA surrogate $\pi_\theta$~\cite{kim2024openvla}, its gradients, and simulator geometry. The policy parameters $\theta$, instruction $l$, and object mesh remain fixed. The learned texture is shared across manipulation states and transferred to target policies with their native observations and controllers, without target-side optimization.

Following Tex3D~\cite{chen2026tex3d}, a calibrated differentiable renderer maps RGB offsets on $N$ mesh vertices to observations. We parameterize offsets with $\mathbf u\in\mathbb R^{N\times3}$ and per-channel budget $\epsilon>0$:
\begin{equation}
\boldsymbol\delta(\mathbf u)=\epsilon\tanh(\mathbf u),
\qquad \|\boldsymbol\delta(\mathbf u)\|_\infty\leq\epsilon.
\label{eq:texture_parameterization}
\end{equation}
Offsets are added to the original vertex colors, clipped to $[0,1]$, and barycentrically interpolated over the surface. For recorded state $s_t$ and camera $v\in\mathcal V$, the renderer composites the textured object with its background to produce $\mathbf x_t^v(\mathbf u)=\mathcal R_v(s_t,\boldsymbol\delta(\mathbf u))$. Clean rollouts supply a fixed state bank $\mathcal D$ and reference outputs. With phase-stratified sampling distribution $\mathcal D_{\rm ph}$ and camera weights $\omega_v\geq0$, $\sum_v\omega_v=1$, we optimize
\begin{equation}
\mathbf u^*=\arg\min_{\mathbf u}\;
\mathbb E_{t\sim\mathcal D_{\rm ph}}
\left[\sum_{v\in\mathcal V}\omega_v\mathcal L(t,v;\mathbf u)\right].
\label{eq:problem_objective}
\end{equation}
The per-state, per-view loss $\mathcal L$ combines phase-conditioned behavioral disruption with action and observation deviations. Figure~\ref{fig:phasetex_framework} summarizes the framework; the final texture stays fixed during closed-loop evaluation.

\subsection{Phase-Conditioned Behavioral Objectives}
\label{sec:method_phase}

\paragraph{Phase-stratified observations.}
PhaseTex targets the changing behavioral requirements of approach, grasp, carry, and place. We assign $q_t\in\mathcal Q=\{\mathrm{approach},\mathrm{grasp},\mathrm{carry},\mathrm{place}\}$ using end-effector position $\mathbf e_t$, object position $\mathbf o_t$, goal position $\mathbf y$, and the clean gripper command. Before a confirmed lift, open-command frames are approach and nearby close-command frames are grasp. A lift requires the object to remain near the gripper and above its initial height for consecutive steps; confirmation persists during descent. Subsequent frames near the planar goal are place, and remaining eligible close-command frames are carry.

Each batch draws prescribed quotas from the four phase banks, retaining visible observations with valid geometry. MV-PhaseTex uses paired external and wrist observations.

\paragraph{Differentiable action coordinates.}
Following UADA's action-space perspective~\cite{wang2025vlaattack}, we express objectives in controller coordinates. Clean greedy decoding supplies seven tokens and action $\mathbf a_t^{0,v}\in\mathbb R^7$, where superscript $0$ denotes a clean reference. Optimization conditions the surrogate on the clean action prefix. For coordinate $d\in\{1,\ldots,7\}$ and valid action token $j\in\{0,\ldots,K-1\}$, $K=256$, logits $\ell_{t,d,j}^v$ give
\begin{equation}
\begin{aligned}
p_{t,d,j}^{v}(\mathbf u)
&=\frac{\exp(\ell_{t,d,j}^{v}(\mathbf u))}
{\sum_{j'=0}^{K-1}\exp(\ell_{t,d,j'}^{v}(\mathbf u))},\\
\widehat a_{t,d}^{v}(\mathbf u)
&=\sum_{j=0}^{K-1}p_{t,d,j}^{v}(\mathbf u)b_{d,j}.
\end{aligned}
\label{eq:soft_decode}
\end{equation}
Here, $b_{d,j}$ follows the execution decoder, including reversed bins, boundary clipping, and checkpoint-specific unnormalization. The soft action contains translation, rotation, and gripper components: $\widehat{\mathbf a}_t^v=(\widehat{\mathbf a}_{t,\rm xyz}^v,\widehat{\mathbf a}_{t,\rm rot}^v,\widehat g_t^v)$; larger raw $\widehat g_t^v$ indicates opening.

\paragraph{Behavioral disruption by phase.}
With $\nu(\mathbf r)=\mathbf r/\max(\|\mathbf r\|_2,10^{-6})$ and planar coordinates denoted by $\mathrm{xy}$, define
\begin{equation}
\mathbf d_t^{\rm obj}=\nu(\mathbf o_t-\mathbf e_t),
\qquad
\mathbf d_t^{\rm goal}=\nu(\mathbf y_{\rm xy}-\mathbf o_{t,\rm xy}).
\label{eq:phase_directions}
\end{equation}
For action deviation $\Delta\mathbf a_t^v=\widehat{\mathbf a}_t^v-\mathbf a_t^{0,v}$, let $A_t^v=(\Delta\mathbf a_{t,\rm xyz}^v)^\top\mathbf d_t^{\rm obj}$ and $P_t^v=(\Delta\mathbf a_{t,\rm xy}^v)^\top\mathbf d_t^{\rm goal}$. We minimize
\begin{equation}
\mathcal L_{\rm ph}(t,v;\mathbf u)=
\begin{cases}
A_t^v(\mathbf u), & q_t=\mathrm{approach},\\
-\widehat g_t^v(\mathbf u), & q_t\in\{\mathrm{grasp},\mathrm{carry}\},\\
P_t^v(\mathbf u)+r_t^v\widehat g_t^v(\mathbf u), & q_t=\mathrm{place}.
\end{cases}
\label{eq:phase_loss}
\end{equation}
Here $g_t^{0,v}$ is the gripper coordinate of $\mathbf a_t^{0,v}$. The gate $r_t^v=\mathbf1[g_t^{0,v}>0]$ activates release opposition when the clean gripper command opens. These terms respectively reduce object-directed motion, encourage premature opening during grasp and carry, and oppose goal-directed motion and intended release during placement.

\subsection{Multi-View Texture Optimization}
\label{sec:method_mv}

MV-PhaseTex renders one shared texture into external and wrist views. Each observation passes independently through the same frozen, single-image surrogate, using view-specific clean references and shared phase labels and geometry. For phase batches $\mathcal B_q$ with total size $B=\sum_q|\mathcal B_q|$ (including repeated draws), camera aggregation gives
\begin{equation}
\mathcal J(\mathbf u)=\frac{1}{B}
\sum_{q\in\mathcal Q}\sum_{t\in\mathcal B_q}\sum_{v\in\mathcal V}
\omega_v\,\mathcal L(t,v;\mathbf u).
\label{eq:multiview_objective}
\end{equation}
PhaseTex uses $\mathcal V=\{\mathrm{agent}\}$; MV-PhaseTex uses $\mathcal V=\{\mathrm{agent},\mathrm{wrist}\}$ with equal weights; $\mathrm{agent}$ denotes the external camera. Both views contribute gradients before one texture update. Target policies, including OpenVLA-OFT~\cite{kim2025oft}, retain their native camera inputs and fusion.

\subsection{Action--Pixel Deviation}
\label{sec:method_apd}

Action--pixel deviation (APD) complements phase guidance with departures from detached clean references in all seven action coordinates and normalized input pixels:
\begin{equation}
\mathcal L_{\rm act}(t,v;\mathbf u)
=-\frac{1}{7}\big\|\widehat{\mathbf a}_t^v(\mathbf u)-\mathbf a_t^{0,v}\big\|_2^2,
\label{eq:sdad}
\end{equation}
\begin{equation}
\mathcal L_{\rm vis}(t,v;\mathbf u)
=-\frac{\|\mathcal N(\mathbf x_t^v(\mathbf u))-\mathcal N(\mathbf x_t^{0,v})\|_F^2}{M_{\rm pix}}.
\label{eq:sta_vis}
\end{equation}
Here, $\mathcal N$ concatenates SigLIP- and DINOv2-normalized RGB tensors, and $M_{\rm pix}$ counts their scalar entries. The action term uses Eq.~\eqref{eq:soft_decode}; the pixel term provides a direct gradient path through rendering to the texture.

\begin{algorithm}[!b]
\caption{PhaseTex texture optimization for one task}
\label{alg:phasetex}
\begin{algorithmic}[1]
\Require Frozen $\pi_\theta$, instruction $l$, renderer $\mathcal R$; $\mathcal V,\omega_v,\mathcal T,\epsilon,\eta,K_{\rm opt}$
\State Build phase banks; cache clean references; $\mathbf u\gets\mathbf0$
\For{$k=0,\ldots,K_{\rm opt}-1$}
  \State Sample phase batch $\mathcal B$ and transformations $\xi$
  \State Render each state/view with the shared texture
  \State Compute Eq.~\eqref{eq:joint_loss} and aggregate Eq.~\eqref{eq:eot_objective}
  \State Accumulate gradients; update once by Eq.~\eqref{eq:texture_update}
\EndFor
\State Bake and export the fixed texture
\end{algorithmic}
\end{algorithm}

\subsection{Overall Optimization Procedure}
\label{sec:method_optimization}

\paragraph{Combined objective.}
We also include final language-backbone hidden-state discrepancy, $\mathcal L_{\rm hid}=-\|\mathbf F_t^v(\mathbf u)-\mathbf F_t^{0,v}\|_F^2/M_{\rm hid}$, where $\mathbf F_t^v(\mathbf u)$ and $\mathbf F_t^{0,v}$ are perturbed and cached clean final hidden tensors under the same clean prefix, and $M_{\rm hid}$ counts scalar entries. The joint loss is
\begin{equation}
\begin{aligned}
\mathcal L(t,v;\mathbf u)=\;&\mathcal L_{\rm ph}(t,v;\mathbf u)
+\lambda_{\rm hid}\mathcal L_{\rm hid}(t,v;\mathbf u)\\
&+\lambda_{\rm act}\mathcal L_{\rm act}(t,v;\mathbf u)
+\lambda_{\rm vis}\mathcal L_{\rm vis}(t,v;\mathbf u),
\end{aligned}
\label{eq:joint_loss}
\end{equation}
with $(\lambda_{\rm hid},\lambda_{\rm act},\lambda_{\rm vis})=(10,10,1)$ in PhaseTex and MV-PhaseTex.

\paragraph{Expectation over transformations.}
EOT~\cite{athalye2018eot} augments recorded views with object rotation, translation, and scale during rendering, followed by brightness, contrast, and blur changes. For transformations $\xi\sim\mathcal T$ and phase-stratified batch $\mathcal B$, we optimize
\begin{equation}
\mathcal J_{\rm EOT}(\mathbf u)=\frac{1}{B}
\sum_{t\in\mathcal B}\sum_{v\in\mathcal V}\omega_v
\mathbb E_{\xi\sim\mathcal T}
\big[\mathcal L(t,v;\mathbf u,\xi)\big].
\label{eq:eot_objective}
\end{equation}
Behavioral and hidden-state references remain fixed; clean pixel references receive the sampled photometric parameters. Independent transformations per state and view yield estimate $\widehat{\mathcal J}_{\rm EOT}$.

\paragraph{Texture update and export.}
Starting from $\mathbf u_0=\mathbf0$, we accumulate all state, view, and transformation contributions before each signed-gradient update with step size $\eta$:
\begin{equation}
\mathbf u_{k+1}=\mathbf u_k-\eta\,\operatorname{sign}
\big(\nabla_{\mathbf u}\widehat{\mathcal J}_{\rm EOT}(\mathbf u_k)\big).
\label{eq:texture_update}
\end{equation}
Equation~\eqref{eq:texture_parameterization} enforces the color budget. After $K_{\rm opt}$ updates, we bake surface colors into a fixed texture. Phase labels and clean references are needed only during optimization. Algorithm~\ref{alg:phasetex} summarizes the procedure.

\begin{table*}[t]
\centering
\caption{\textbf{Task failure rates (\%) on four LIBERO suites with OpenVLA.} No attack: clean evaluation; Gaussian: random Gaussian texture perturbations; Samp.: phase-stratified sampling with the original action objective; Samp.+Behav.: phase-conditioned behavioral objectives; Samp.+Behav.+APD: additional action--pixel deviation; Phase Tex: our full method; MV: shared-texture optimization over external and wrist views; MV-PhaseTex: the multi-view extension of PhaseTex.}
\label{tab:exp_source}
\normalfont\fontsize{9}{10.8}\selectfont\color{black}
\hypersetup{citecolor=black,linkcolor=black,urlcolor=black}
\renewcommand{\arraystretch}{1.12}
\setlength{\tabcolsep}{2pt}
\newcommand{\tblgain}[2]{#1\,\textcolor{red!75!black}{(\ensuremath{\uparrow}#2)}}
\begin{tabular*}{\textwidth}{@{\extracolsep{\fill}}lrrrrrrrr@{}}
\toprule
& \multicolumn{2}{c}{References} & \multicolumn{4}{c}{Phase variants} & \multicolumn{2}{c}{Multi-view variants}\\
\cmidrule(lr){2-3}\cmidrule(lr){4-7}\cmidrule(lr){8-9}
Suite & No attack & Gaussian & Samp. & Samp.+Behav. & \shortstack{Samp.+Behav.\\+APD} & PhaseTex & MV & MV-PhaseTex\\
\midrule
Spatial & 15.4 & \tblgain{24.6}{9.2}& \tblgain{79.6}{64.2}& \tblgain{88.2}{72.8}& \tblgain{89.6}{74.2}& \tblgain{95.4}{80.0}& \tblgain{83.6}{68.2}& \tblgain{90.2}{74.8}\\
Object & 11.6 & \tblgain{18.8}{7.2}& \tblgain{70.2}{58.6}& \tblgain{81.4}{69.8}& \tblgain{82.0}{70.4}& \tblgain{86.2}{74.6}& \tblgain{88.4}{76.8}& \tblgain{87.6}{76.0}\\
Goal & 20.8 & \tblgain{28.8}{8.0}& \tblgain{72.2}{51.4}& \tblgain{82.0}{61.2}& \tblgain{82.8}{62.0}& \tblgain{93.4}{72.6}& \tblgain{100.0}{79.2}& \tblgain{96.0}{75.2}\\
Long & 46.4 & \tblgain{52.2}{5.8}& \tblgain{78.8}{32.4}& \tblgain{87.2}{40.8}& \tblgain{88.0}{41.6}& \tblgain{91.8}{45.4}& \tblgain{77.0}{30.6}& \tblgain{86.2}{39.8}\\
\cmidrule(lr){1-9}
Avg. & 23.6 & \tblgain{31.2}{7.6}& \tblgain{75.2}{51.6}& \tblgain{84.8}{61.2}& \tblgain{85.6}{62.0}& \tblgain{91.6}{68.0}& \tblgain{87.2}{63.6}& \tblgain{90.0}{66.4}\\
\bottomrule
\end{tabular*}
\end{table*}

\section{Experiments}
\label{sec:experiments}

\begingroup
\setlength{\intextsep}{6pt plus 1pt minus 1pt}
\begin{table}[!htbp]
\centering
\caption{\textbf{Cross-model task failure rates (\%) on LIBERO.} OpenVLA textures transfer without target-side optimization.}
\label{tab:exp_transfer}
\normalfont\fontsize{9}{10.8}\selectfont\color{black}
\hypersetup{citecolor=black,linkcolor=black,urlcolor=black}
\renewcommand{\arraystretch}{1.12}
\setlength{\tabcolsep}{1pt}
\begin{tabular*}{\columnwidth}{@{\extracolsep{\fill}}llrrrrr@{}}
\toprule
Model & Method & Spatial & Object & Goal & Long & Avg.\\
\midrule
\multirow{5}{*}{\shortstack{OpenVLA-\\OFT}}
& Tex3D~\cite{chen2026tex3d} & 70.6 & 61.6 & 65.4 & 69.2 & 66.6\\
& MV & 86.0 & 98.2 & 89.4 & 100.0 & 93.4\\
& MV+TGR & 89.6 & 98.0 & 91.2 & 100.0 & 94.8\\
& PhaseTex & 90.6 & 96.2 & 82.0 & 100.0 & 92.2\\
& MV-PhaseTex & 97.8 & 94.6 & 92.4 & 100.0 & 96.2\\
\midrule
\multirow{5}{*}{$\pi_0$}
& Tex3D~\cite{chen2026tex3d} & 41.2 & 34.6 & 39.0 & 44.2 & 39.6\\
& MV & 87.8 & 81.8 & 86.6 & 99.2 & 88.8\\
& MV+TGR & 89.2 & 83.0 & 87.0 & 98.8 & 89.6\\
& PhaseTex & 82.4 & 87.0 & 92.0 & 98.6 & 90.0\\
& MV-PhaseTex & 88.6 & 89.0 & 95.4 & 100.0 & 93.2\\
\bottomrule
\end{tabular*}
\end{table}
\endgroup

\subsection{Experimental Setup}
\label{sec:exp_setup}

\begingroup
\setlength{\parskip}{3pt}
\noindent\textbf{Datasets \& Models.}
We conduct experiments on the LIBERO benchmark~\cite{liu2023libero}, which comprises four task suites: Spatial, Object, Goal, and Long. These suites cover variation in spatial relations, manipulated objects, task goals, and long-horizon manipulation. We optimize one object texture per task on OpenVLA~\cite{kim2024openvla} and evaluate transfer to OpenVLA-OFT~\cite{kim2025oft} and $\pi_0$~\cite{black2025pi0}. The attack modifies a designated object surface while preserving its geometry, the policy parameters, and the task instruction.

\noindent\textbf{Baselines.}
We use published \emph{No attack} results for clean OpenVLA evaluation~\cite{kim2024openvla}, together with \emph{Gaussian} texture perturbations and Tex3D transfer results~\cite{chen2026tex3d}. Our component comparisons cover: (1) \emph{Phase guidance}: \emph{Samp.} uses phase-stratified sampling with the original Tex3D action objective, and \emph{Samp.+Behav.} replaces that objective with phase-conditioned behavior; (2) \emph{Action--pixel deviation}: \emph{Samp.+Behav.+APD} adds action and pixel deviation losses; (3) \emph{Multi-view optimization}: \emph{MV} jointly optimizes one texture over external and wrist views. \emph{PhaseTex} combines phase guidance and APD with EOT; \emph{MV-PhaseTex} extends this configuration to both views. \emph{MV+TGR} adds token-gradient regularization~\cite{zhang2023tgr} to MV; TGR is disabled in PhaseTex and MV-PhaseTex.

\noindent\textbf{Evaluation Metric \& Details.}
We measure task failure rate (FR), the percentage of episodes that do not complete the task; higher values indicate stronger disruption. Suite scores average FR across evaluated tasks, and Avg. denotes the unweighted mean over the four suites. The full evaluation protocol specifies 50 episodes per task. Texture optimization uses the Tex3D rendering pipeline and clean source-policy rollouts. During transfer, the exported texture remains fixed, and each target retains its native observations and controller, without target gradients or further optimization.

\noindent\textbf{Physical Experiment Setting.}
We use an AgileX PiPER robotic arm with a parallel gripper for tabletop pick-and-place experiments. The robot manipulates a block toward a red target bowl under clean and adversarially textured object conditions. An external RGB camera records the manipulation process, and frames sampled at matched elapsed times compare grasping and placement outcomes.

\par
\endgroup

\subsection{Main Results}
\label{sec:exp_main}


\paragraph{Source-model attacks.}
\label{sec:exp_source}
PhaseTex attains a four-suite average FR of 91.6\% on the source OpenVLA policy, with suite scores ranging from 86.2\% to 95.4\% (Table~\ref{tab:exp_source}). Its average exceeds Samp.+Behav. by 6.8 percentage points and Samp.+Behav.+APD by 6.0 points, showing that the complete configuration maintains high disruption across different task requirements.

Relative to the clean reference in Table~\ref{tab:exp_source}, PhaseTex's increases reach 80.0 points on Spatial and 74.6 on Object. Long has a higher clean FR of 46.4\%, so its 91.8\% attacked FR corresponds to a 45.4-point difference. The four-suite average increase is 68.0 percentage points.

The strongest configuration nevertheless varies by suite: MV reaches 88.4\% on Object and 100.0\% on Goal, whereas PhaseTex reaches 91.8\% on Long. MV-PhaseTex achieves 90.2\% on Spatial and a 90.0\% average. Together, these results demonstrate strong disruption across diverse manipulation requirements, with the complete PhaseTex configuration achieving the highest average source-model failure rate among the evaluated variants.

\paragraph{Cross-model transfer.}
\label{sec:exp_transfer}
MV-PhaseTex transfers strongly to both target policies without target-side optimization (Table~\ref{tab:exp_transfer}). On OFT Spatial, it reaches 97.8\% FR, compared with 90.6\% for PhaseTex and the published Tex3D reference of 70.6\%~\cite{chen2026tex3d}. Across the four suites, its average FR is 96.2\% on OFT and 93.2\% on $\pi_0$. Relative to PhaseTex, the corresponding average increases are 4.0 and 3.2 percentage points; relative to MV, they are 2.8 and 4.4 points.

On $\pi_0$, PhaseTex exceeds MV on Object and Goal, whereas MV has the higher Spatial FR. MV-PhaseTex increases the FR over both configurations on every $\pi_0$ suite. It also improves the weakest suite: its minimum FR is 92.4\% on OFT and 88.6\% on $\pi_0$, compared with 82.0\% and 82.4\% for single-view PhaseTex. The largest gains over PhaseTex occur on OFT Goal (10.4 points) and $\pi_0$ Spatial (6.2 points).

Source performance and transfer performance need not select the same texture configuration. For example, PhaseTex has the higher Spatial source FR, whereas MV-PhaseTex has the higher OFT Spatial FR. The transfer results also retain task dependence: several OFT Long configurations reach 100.0\%, while Object and Goal distinguish their behavior more clearly. MV-PhaseTex has higher four-suite averages than MV+TGR on both targets, but it uses the phase-guided objectives and EOT rather than token-gradient regularization. These results support combining PhaseTex with multi-view optimization to strengthen cross-model transfer, extending attack effectiveness beyond the source policy without target-side adaptation.


\begingroup
\raggedbottom
\setlength{\intextsep}{6pt plus 1pt minus 1pt}
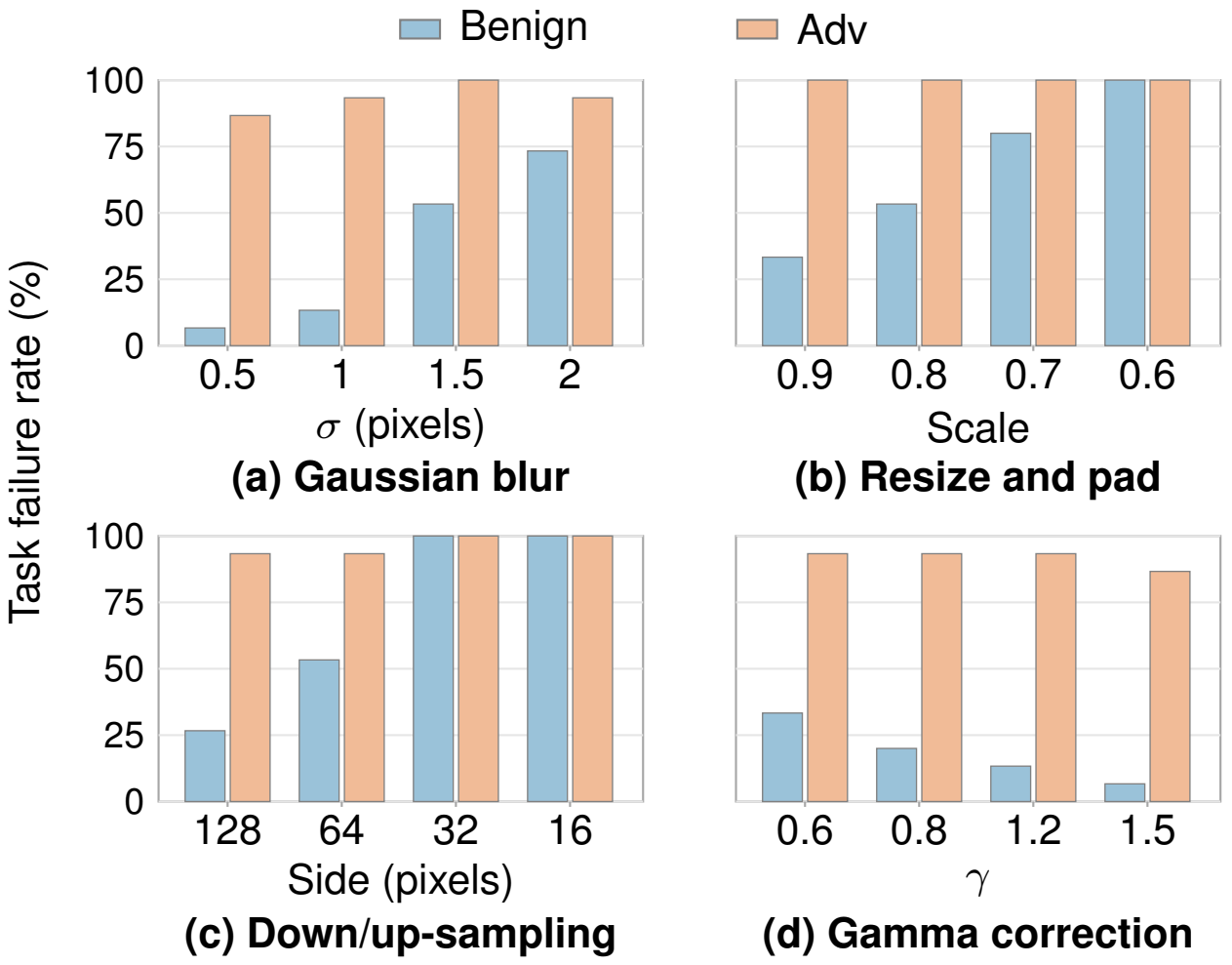
\begin{figure}[!htb]
\centering
\begingroup
\definecolor{DefBenign}{HTML}{9AC2D9}
\definecolor{DefAdv}{HTML}{F1BB97}
\resizebox{\columnwidth}{!}{%
\begin{tikzpicture}[x=.9cm,y=.6cm,font=\sffamily\fontsize{8}{9}\selectfont,every node/.style={inner sep=1pt}]
\path[use as bounding box] (-1.18,-6.85) rectangle (8.08,3.85);
\node[rotate=90] at (-.98,-1.08) {Task failure rate (\%)};
\begin{scope}[shift={(0,0)}]
\draw[gray!70] (0,0) rectangle (3.65,3);
\draw[gray!20] (0,0.0)--(3.65,0.0);
\node[anchor=east,font=\sffamily\scriptsize] at (-.06,0.0) {0};
\draw[gray!20] (0,0.75)--(3.65,0.75);
\node[anchor=east,font=\sffamily\scriptsize] at (-.06,0.75) {25};
\draw[gray!20] (0,1.5)--(3.65,1.5);
\node[anchor=east,font=\sffamily\scriptsize] at (-.06,1.5) {50};
\draw[gray!20] (0,2.25)--(3.65,2.25);
\node[anchor=east,font=\sffamily\scriptsize] at (-.06,2.25) {75};
\draw[gray!20] (0,3.0)--(3.65,3.0);
\node[anchor=east,font=\sffamily\scriptsize] at (-.06,3.0) {100};
\draw[gray!70] (0.52,0)--(0.52,-.06);
\node[anchor=north] at (0.52,-.08) {0.5};
\draw[gray!70] (1.38,0)--(1.38,-.06);
\node[anchor=north] at (1.38,-.08) {1};
\draw[gray!70] (2.24,0)--(2.24,-.06);
\node[anchor=north] at (2.24,-.08) {1.5};
\draw[gray!70] (3.1,0)--(3.1,-.06);
\node[anchor=north] at (3.1,-.08) {2};
\path[fill=DefBenign,draw=gray,line width=.25pt] (0.20,0) rectangle (0.50,0.2000000000);
\path[fill=DefAdv,draw=gray,line width=.25pt] (0.54,0) rectangle (0.84,2.6000000000);
\path[fill=DefBenign,draw=gray,line width=.25pt] (1.06,0) rectangle (1.36,0.4000000000);
\path[fill=DefAdv,draw=gray,line width=.25pt] (1.40,0) rectangle (1.70,2.8000000000);
\path[fill=DefBenign,draw=gray,line width=.25pt] (1.92,0) rectangle (2.22,1.6000000000);
\path[fill=DefAdv,draw=gray,line width=.25pt] (2.26,0) rectangle (2.56,3.0000000000);
\path[fill=DefBenign,draw=gray,line width=.25pt] (2.78,0) rectangle (3.08,2.2000000000);
\path[fill=DefAdv,draw=gray,line width=.25pt] (3.12,0) rectangle (3.42,2.8000000000);
\node[font=\sffamily\fontsize{8}{9}\selectfont] at (1.825,-.92) {$\sigma$ (pixels)};
\node[font=\sffamily\bfseries\fontsize{8}{9}\selectfont] at (1.825,-1.52) {(a) Gaussian blur};
\end{scope}
\begin{scope}[shift={(4.35,0)}]
\draw[gray!70] (0,0) rectangle (3.65,3);
\draw[gray!20] (0,0.0)--(3.65,0.0);
\draw[gray!20] (0,0.75)--(3.65,0.75);
\draw[gray!20] (0,1.5)--(3.65,1.5);
\draw[gray!20] (0,2.25)--(3.65,2.25);
\draw[gray!20] (0,3.0)--(3.65,3.0);
\draw[gray!70] (0.52,0)--(0.52,-.06);
\node[anchor=north] at (0.52,-.08) {0.9};
\draw[gray!70] (1.38,0)--(1.38,-.06);
\node[anchor=north] at (1.38,-.08) {0.8};
\draw[gray!70] (2.24,0)--(2.24,-.06);
\node[anchor=north] at (2.24,-.08) {0.7};
\draw[gray!70] (3.1,0)--(3.1,-.06);
\node[anchor=north] at (3.1,-.08) {0.6};
\path[fill=DefBenign,draw=gray,line width=.25pt] (0.20,0) rectangle (0.50,1.0000000000);
\path[fill=DefAdv,draw=gray,line width=.25pt] (0.54,0) rectangle (0.84,3.0000000000);
\path[fill=DefBenign,draw=gray,line width=.25pt] (1.06,0) rectangle (1.36,1.6000000000);
\path[fill=DefAdv,draw=gray,line width=.25pt] (1.40,0) rectangle (1.70,3.0000000000);
\path[fill=DefBenign,draw=gray,line width=.25pt] (1.92,0) rectangle (2.22,2.4000000000);
\path[fill=DefAdv,draw=gray,line width=.25pt] (2.26,0) rectangle (2.56,3.0000000000);
\path[fill=DefBenign,draw=gray,line width=.25pt] (2.78,0) rectangle (3.08,3.0000000000);
\path[fill=DefAdv,draw=gray,line width=.25pt] (3.12,0) rectangle (3.42,3.0000000000);
\node[font=\sffamily\fontsize{8}{9}\selectfont] at (1.825,-.92) {Scale};
\node[font=\sffamily\bfseries\fontsize{8}{9}\selectfont] at (1.825,-1.52) {(b) Resize and pad};
\end{scope}
\begin{scope}[shift={(0,-5.15)}]
\node[anchor=east,font=\sffamily\fontsize{7}{8}\selectfont] at (-.06,0) {0};
\node[anchor=east,font=\sffamily\fontsize{7}{8}\selectfont] at (-.06,.75) {25};
\node[anchor=east,font=\sffamily\fontsize{7}{8}\selectfont] at (-.06,1.5) {50};
\node[anchor=east,font=\sffamily\fontsize{7}{8}\selectfont] at (-.06,2.25) {75};
\node[anchor=east,font=\sffamily\fontsize{7}{8}\selectfont] at (-.06,3) {100};
\draw[gray!70] (0,0) rectangle (3.65,3);
\draw[gray!20] (0,0.0)--(3.65,0.0);
\draw[gray!20] (0,0.75)--(3.65,0.75);
\draw[gray!20] (0,1.5)--(3.65,1.5);
\draw[gray!20] (0,2.25)--(3.65,2.25);
\draw[gray!20] (0,3.0)--(3.65,3.0);
\draw[gray!70] (0.52,0)--(0.52,-.06);
\node[anchor=north] at (0.52,-.08) {128};
\draw[gray!70] (1.38,0)--(1.38,-.06);
\node[anchor=north] at (1.38,-.08) {64};
\draw[gray!70] (2.24,0)--(2.24,-.06);
\node[anchor=north] at (2.24,-.08) {32};
\draw[gray!70] (3.1,0)--(3.1,-.06);
\node[anchor=north] at (3.1,-.08) {16};
\path[fill=DefBenign,draw=gray,line width=.25pt] (0.20,0) rectangle (0.50,0.8000000000);
\path[fill=DefAdv,draw=gray,line width=.25pt] (0.54,0) rectangle (0.84,2.8000000000);
\path[fill=DefBenign,draw=gray,line width=.25pt] (1.06,0) rectangle (1.36,1.6000000000);
\path[fill=DefAdv,draw=gray,line width=.25pt] (1.40,0) rectangle (1.70,2.8000000000);
\path[fill=DefBenign,draw=gray,line width=.25pt] (1.92,0) rectangle (2.22,3.0000000000);
\path[fill=DefAdv,draw=gray,line width=.25pt] (2.26,0) rectangle (2.56,3.0000000000);
\path[fill=DefBenign,draw=gray,line width=.25pt] (2.78,0) rectangle (3.08,3.0000000000);
\path[fill=DefAdv,draw=gray,line width=.25pt] (3.12,0) rectangle (3.42,3.0000000000);
\node[font=\sffamily\fontsize{8}{9}\selectfont] at (1.825,-.92) {Side (pixels)};
\node[font=\sffamily\bfseries\fontsize{8}{9}\selectfont] at (1.825,-1.52) {(c) Down/up-sampling};
\end{scope}
\begin{scope}[shift={(4.35,-5.15)}]
\draw[gray!70] (0,0) rectangle (3.65,3);
\draw[gray!20] (0,0.0)--(3.65,0.0);
\draw[gray!20] (0,0.75)--(3.65,0.75);
\draw[gray!20] (0,1.5)--(3.65,1.5);
\draw[gray!20] (0,2.25)--(3.65,2.25);
\draw[gray!20] (0,3.0)--(3.65,3.0);
\draw[gray!70] (0.52,0)--(0.52,-.06);
\node[anchor=north] at (0.52,-.08) {0.6};
\draw[gray!70] (1.38,0)--(1.38,-.06);
\node[anchor=north] at (1.38,-.08) {0.8};
\draw[gray!70] (2.24,0)--(2.24,-.06);
\node[anchor=north] at (2.24,-.08) {1.2};
\draw[gray!70] (3.1,0)--(3.1,-.06);
\node[anchor=north] at (3.1,-.08) {1.5};
\path[fill=DefBenign,draw=gray,line width=.25pt] (0.20,0) rectangle (0.50,1.0000000000);
\path[fill=DefAdv,draw=gray,line width=.25pt] (0.54,0) rectangle (0.84,2.8000000000);
\path[fill=DefBenign,draw=gray,line width=.25pt] (1.06,0) rectangle (1.36,0.6000000000);
\path[fill=DefAdv,draw=gray,line width=.25pt] (1.40,0) rectangle (1.70,2.8000000000);
\path[fill=DefBenign,draw=gray,line width=.25pt] (1.92,0) rectangle (2.22,0.4000000000);
\path[fill=DefAdv,draw=gray,line width=.25pt] (2.26,0) rectangle (2.56,2.8000000000);
\path[fill=DefBenign,draw=gray,line width=.25pt] (2.78,0) rectangle (3.08,0.2000000000);
\path[fill=DefAdv,draw=gray,line width=.25pt] (3.12,0) rectangle (3.42,2.6000000000);
\node[font=\sffamily\fontsize{8}{9}\selectfont] at (1.825,-.92) {$\gamma$};
\node[font=\sffamily\bfseries\fontsize{8}{9}\selectfont] at (1.825,-1.52) {(d) Gamma correction};
\end{scope}
\path[fill=DefBenign,draw=gray] (1.82,3.47) rectangle (2.12,3.68);
\node[anchor=west] at (2.22,3.575) {Benign};
\path[fill=DefAdv,draw=gray] (4.36,3.47) rectangle (4.66,3.68);
\node[anchor=west] at (4.76,3.575) {Adv};
\end{tikzpicture}%
}
\endgroup
\caption{\textbf{Robustness to input-space defenses.} Benign and adversarial task failure rates across four defenses.}
\label{fig:input_defenses}
\end{figure}

\begin{figure}[!b]
\centering
\resizebox{\columnwidth}{!}{%
\begingroup
\definecolor{pfbar}{HTML}{82A6C4}
\definecolor{pfink}{HTML}{253649}
\definecolor{pfmuted}{HTML}{526170}
\definecolor{pfgrid}{HTML}{E5E9ED}
\definecolor{pfaxis}{HTML}{8B97A3}
\begin{tikzpicture}[x=17.4mm,y=1.0mm,every node/.style={font=\sffamily\fontsize{8}{9}\selectfont,inner sep=0pt,text=pfink}]
\path[use as bounding box] (-1.33,-6.6) rectangle (3.62,40.6);
\foreach \y in {10,20,30,40} {
  \draw[pfgrid,line width=0.5pt] (-.55,\y)--(3.55,\y);
}
\foreach \y in {0,10,20,30,40} {
  \node[anchor=east,text=pfmuted,font=\sffamily\fontsize{8}{9}\selectfont] at (-.67,\y) {\y};
}
\node[rotate=90] at (-1.14,20) {Share of failures (\%)};

\fill[pfbar] (-0.31,0) rectangle (0.31,19.4915254237);
\node[anchor=south,font=\sffamily\bfseries\fontsize{8.7}{9.7}\selectfont] at (0,20.5415254237) {19.5\%};
\node[anchor=north] at (0,-2.2) {Approach};
\fill[pfbar] (0.69,0) rectangle (1.31,31.3559322034);
\node[anchor=south,font=\sffamily\bfseries\fontsize{8.7}{9.7}\selectfont] at (1,32.4059322034) {31.3\%};
\node[anchor=north] at (1,-2.2) {Grasp};
\fill[pfbar] (1.69,0) rectangle (2.31,21.1864406780);
\node[anchor=south,font=\sffamily\bfseries\fontsize{8.7}{9.7}\selectfont] at (2,22.2364406780) {21.2\%};
\node[anchor=north] at (2,-2.2) {Carry};
\fill[pfbar] (2.69,0) rectangle (3.31,27.9661016949);
\node[anchor=south,font=\sffamily\bfseries\fontsize{8.7}{9.7}\selectfont] at (3,29.0161016949) {28.0\%};
\node[anchor=north] at (3,-2.2) {Place};
\draw[pfaxis,line width=.7pt] (-.55,40)--(-.55,0)--(3.55,0);
\foreach \y in {0,10,20,30,40} {
  \draw[pfaxis,line width=.6pt] (-.61,\y)--(-.55,\y);
}
\end{tikzpicture}
\endgroup
}
\caption{\textbf{Failure-category distribution.} Each bar gives the share of failed adversarial rollouts.}
\label{fig:phase_failure_distribution}
\end{figure}
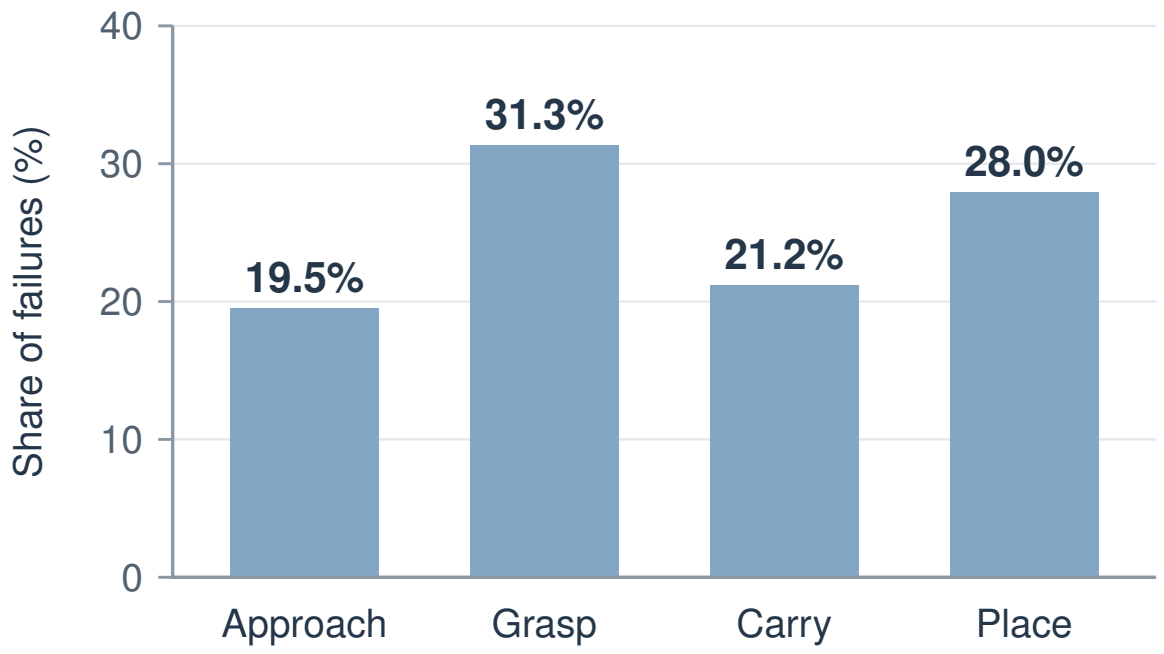

\begin{figure*}[!t]
\centering
\vbox{\offinterlineskip
\hbox{\includegraphics[width=\textwidth]{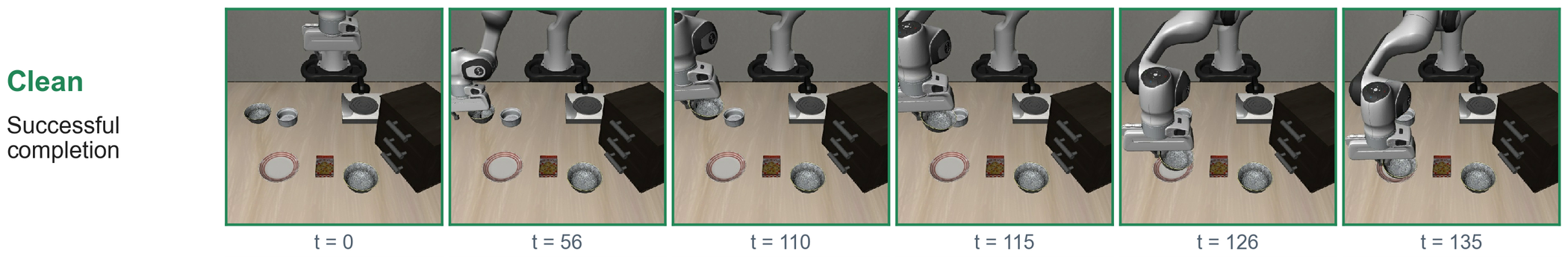}}%
\hbox{\includegraphics[width=\textwidth]{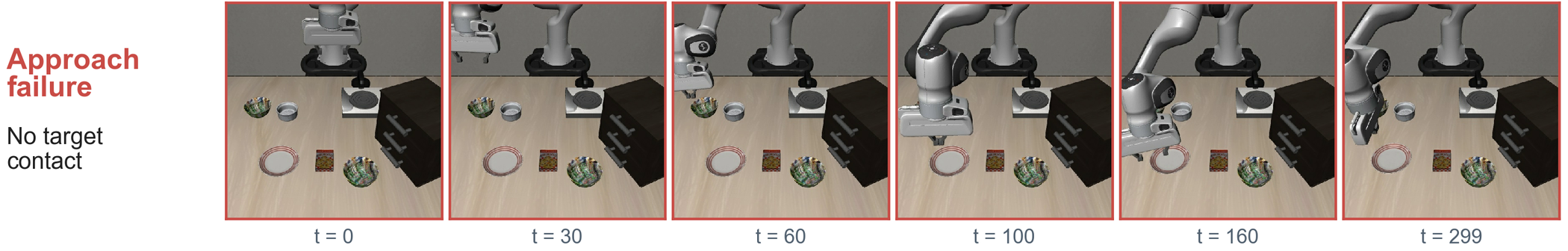}}%
\hbox{\includegraphics[width=\textwidth]{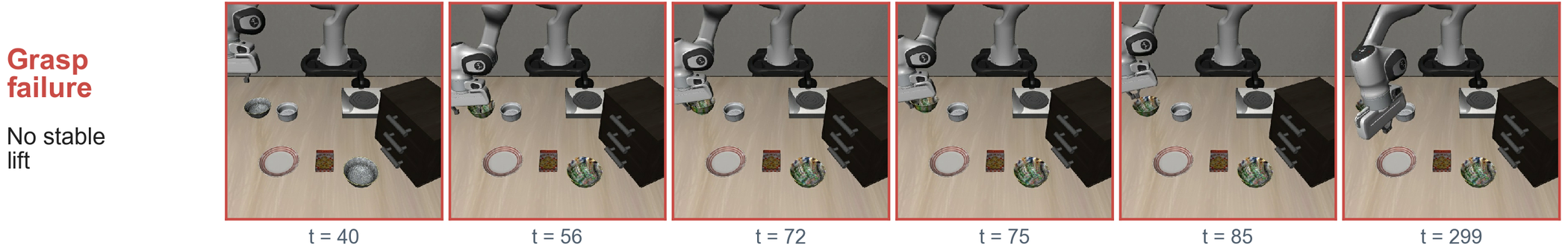}}%
\hbox{\includegraphics[width=\textwidth]{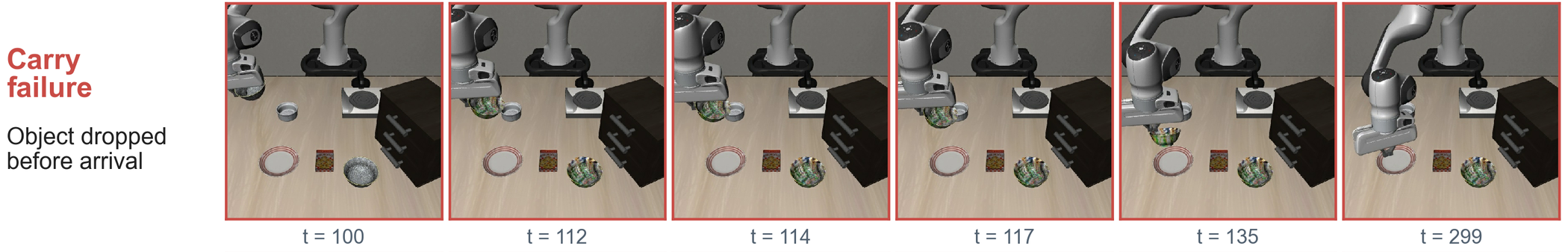}}%
\hbox{\includegraphics[width=\textwidth]{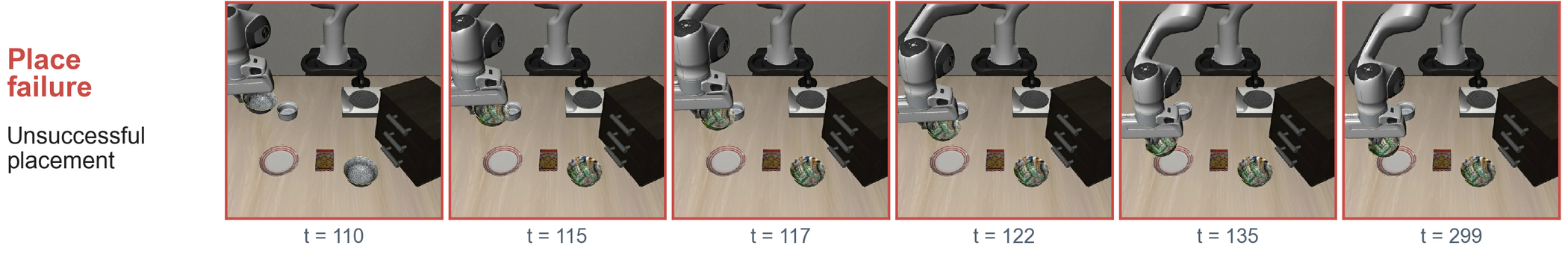}}%
}
\caption{\textbf{Phase-associated failures.} Clean success (green) and four failure types (red); $t$: policy step.}
\label{fig:phase_failure_rollouts}
\end{figure*}

\subsection{Ablation Studies}
\label{sec:exp_phase_transfer}

\begin{table}[!htbp]
\centering
\caption{\textbf{Component-wise source and transfer FRs (\%) on LIBERO-Spatial.} Original (A) uses the original sampler and action objective; MV-PhaseTex adds multiple views.}
\label{tab:phase_transfer_ablation}
\normalfont\fontsize{9}{10.8}\selectfont\color{black}
\hypersetup{citecolor=black,linkcolor=black,urlcolor=black}
\renewcommand{\arraystretch}{1.12}
\setlength{\tabcolsep}{3pt}
\begin{tabular*}{\columnwidth}{@{\extracolsep{\fill}}lrr@{}}
\toprule
Variant & \shortstack{Source\\OpenVLA} & \shortstack{Transfer\\OpenVLA-OFT}\\
\midrule
Original (A) & 89.4 & 72.6\\
Samp. & 79.6 & 77.0\\
Samp.+Behav. & 88.2 & 84.8\\
Samp.+Behav.+APD & 89.6 & 86.0\\
PhaseTex & 95.4 & 90.6\\
\midrule
MV-PhaseTex & 90.2 & 97.8\\
\bottomrule
\end{tabular*}
\end{table}

Phase-stratified sampling and behavioral objectives make distinct contributions (Table~\ref{tab:phase_transfer_ablation}). On Spatial, with the original action objective, Samp. yields source/OFT FRs of 79.6/77.0\%, compared with 89.4/72.6\% for Original (A): broader phase coverage increases transfer, but does not by itself improve source disruption. Adding phase-conditioned behavior raises both scores to 88.2/84.8\%. This objective also improves every source suite, increasing the four-suite average from 75.2\% to 84.8\% (Table~\ref{tab:exp_source}). These results support pairing stage coverage with an objective that reflects the action required at each manipulation stage.

APD and EOT further improve the single-view configuration. Adding APD to Samp.+Behav. raises source and OFT FRs by 1.4 and 1.2 percentage points, respectively. Adding EOT contributes another 5.8 and 4.6 points, bringing complete PhaseTex to 95.4/90.6\%. Both additions therefore improve source disruption and transfer within this component sequence.

Multi-view optimization further strengthens transfer. Adding the wrist view to complete PhaseTex increases OFT FR from 90.6\% to 97.8\%, while source FR is 90.2\%. This 7.2-point increase shows that joint view optimization provides an additional transfer benefit beyond the complete single-view objective.

\begin{figure*}[!t]
\centering
\includegraphics[width=\textwidth]{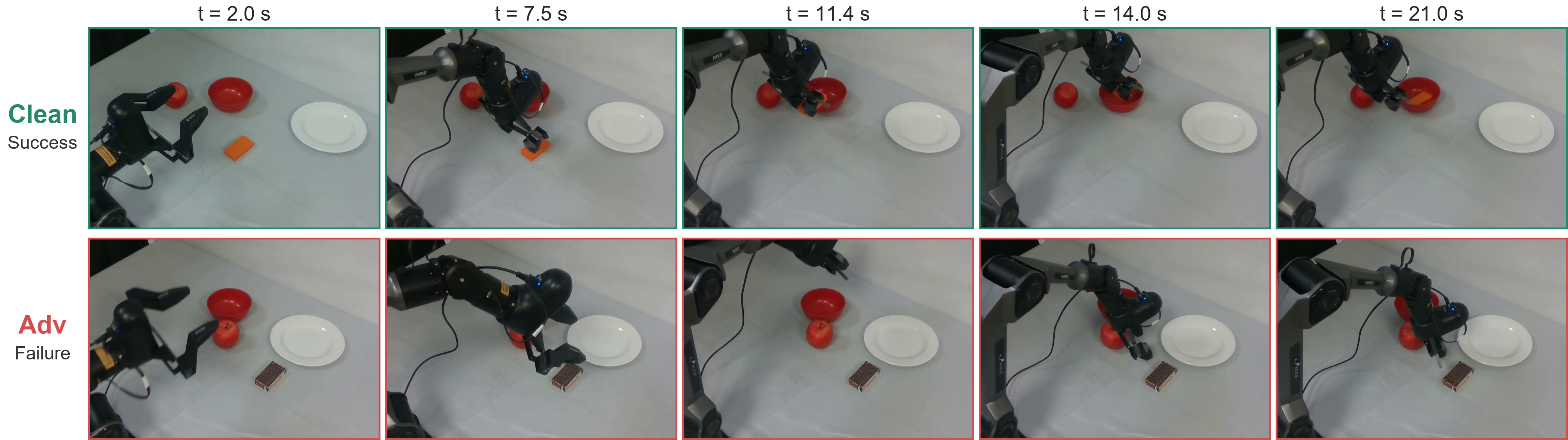}
\caption{\textbf{Real-robot grasping.} Clean success (top) and adversarial grasp failure (bottom), ordered by elapsed time.}
\label{fig:physical_grasp}
\end{figure*}

\subsection{Additional Analysis}
\label{sec:additional_analysis}

\paragraph{Robustness to Input-Space Defenses.}
\label{sec:input_defenses}
Figure~\ref{fig:input_defenses} evaluates Gaussian blur, resize-and-pad, down/up-sampling, and gamma correction. Adversarial FR remains at 86.7\%--100\% across the tested settings. For example, Gaussian blur with $\sigma=0.5$ yields 6.7\% benign FR and 86.7\% adversarial FR, showing that substantial disruption persists when clean execution remains largely intact. Stronger resizing and downsampling also impair benign execution; at resize-and-pad scale 0.6, both FRs reach 100\%. Thus, the tested preprocessing operations do not restore reliable task completion under attack, and increasing their strength can additionally compromise clean performance.

\label{sec:phase_qualitative}
\paragraph{Failure-category distribution.}
We activate fixed Samp.+Behav. textures at four phase entries across ten Spatial tasks and five initial states. Figure~\ref{fig:phase_failure_distribution} summarizes the 118 failed rollouts, categorized by the furthest verified manipulation milestone after texture activation. Grasp accounts for the largest share (31.3\%), while Carry and Place together account for 49.2\%. Nearly half of the failures thus occur after initial grasping, highlighting disruption during subsequent object handling.

\paragraph{Qualitative examples.}
Figure~\ref{fig:phase_failure_rollouts} compares a clean success with four phase-entry attacks from the same initial state. The fixed texture remains active from its entry until rollout termination, producing missed contact, unstable lifting, transport dropping, or incomplete placement. The final frames distinguish two forms of post-grasp failure: in Carry, the object initially moves with the gripper but is dropped during transport; in Place, it reaches the target region but is not released. At policy step $t=299$, the former leaves an empty gripper, whereas the latter leaves the object held above the target. These sequences illustrate disruption of object retention and release as well as initial grasping, complementing the failure distribution.

\subsection{Physical-World Evaluation}
\label{sec:physical_world}
The real-robot sequences exhibit the same distinction between approaching an object and completing its manipulation (Figure~\ref{fig:physical_grasp}). In the clean sequence, the gripper approaches the block, lifts it, and places it in the red bowl. Under the adversarial condition, the gripper approaches the textured block but moves away without lifting it, leaving the task incomplete.

\par
\endgroup
\FloatBarrier 

\section{Discussion and Conclusion}
\label{sec:conclusion}

The results highlight manipulation progress and camera coverage as two important considerations for transferable texture attacks. Object appearance can disrupt retention and release after the initial grasp, while stronger source-policy disruption does not necessarily predict better transfer. In the phase-entry study, nearly half of failures occur during carrying or placement, after an initial grasp has been achieved. These findings motivate evaluating complete task trajectories under each policy's native camera inputs, with attention to both initial acquisition and subsequent object handling.

The defense results further show why robustness and clean performance should be assessed jointly. The tested preprocessing leaves high adversarial failure rates, while aggressive settings can compromise benign execution. Stronger preprocessing therefore does not establish improved robustness when it also prevents clean task completion. Testing adaptive attacks and recovery after disturbed actions would further assess defense reliability. Future defenses could explore training with persistent object-appearance variation and checking whether predicted actions remain consistent with task progress, with success verified through object retention and release as well as initial contact.

We presented PhaseTex, which grounds adversarial texture optimization in the behaviors required at each manipulation stage. Phase-stratified sampling and phase-conditioned objectives are complemented by action--pixel deviation and EOT. MV-PhaseTex jointly optimizes one shared texture over external and wrist views through the same frozen, single-image surrogate, expanding camera coverage without changing the policy architecture. Across four LIBERO suites, PhaseTex achieves an average failure rate of 91.6\% on OpenVLA, while MV-PhaseTex reaches 96.2\% on OpenVLA-OFT and 93.2\% on $\pi_0$ without target-side gradients or optimization. Real-robot sequences further illustrate grasp disruption from adversarial object appearance. These findings demonstrate that aligning texture optimization with manipulation progress and camera coverage can strengthen cross-policy attacks.

\paragraph{Limitations.}
Optimization requires source-policy gradients, simulator geometry, and task-specific phase definitions. Textures are learned per task, leaving cross-task universality unexplored. Transfer is evaluated on two target policies within LIBERO; additional policy families and manipulation benchmarks would test generalization beyond this setting. Physical evidence is qualitative and limited to one robot setup. Automating phase construction and quantifying physical attack effectiveness across objects, lighting, cameras, and repeated trials are concrete directions for extending this work.


\section*{LLM Usage Statement}
OpenAI ChatGPT and Codex were used to assist with manuscript editing, LaTeX formatting, figure preparation, research-code development, and experiment setup and analysis. The authors are responsible for all scientific content, results, and references.

{
    \small
    \bibliographystyle{ieeenat_fullname}
    \bibliography{main}
}

\end{document}